\documentclass[10pt,letterpaper]{article}
\pdftrailerid{}
\usepackage[T1]{fontenc}
\usepackage[letterpaper,left=1.05in,right=1.05in,top=.70in,bottom=.77in,footskip=23pt]{geometry}
\usepackage{amsmath,amssymb,amsfonts}
\usepackage{newtxtext,newtxmath}
\usepackage[scaled=.94]{helvet}
\usepackage{microtype,graphicx,booktabs,array,float,placeins}
\usepackage[table]{xcolor}
\usepackage{tcolorbox}
\usepackage{caption}
\usepackage[numbers,sort&compress]{natbib}
\usepackage{algorithm,algpseudocode,needspace}
\usepackage{titlesec,fancyhdr}
\usepackage[colorlinks,allcolors=linkblue,bookmarksnumbered,pdfdisplaydoctitle]{hyperref}
\definecolor{ink}{HTML}{151B2B}
\definecolor{linkblue}{HTML}{314D9A}
\definecolor{quiet}{HTML}{515969}
\definecolor{rulegray}{HTML}{CBD1DB}
\definecolor{coverink}{HTML}{1C2B34}
\definecolor{abstractfill}{HTML}{F1F4F6}
\usepackage[capitalize]{cleveref}
\crefname{section}{Sec.}{Secs.}
\Crefname{section}{Section}{Sections}
\crefname{table}{Tab.}{Tabs.}
\Crefname{table}{Table}{Tables}
\hypersetup{pdftitle={Consecutive Action Chunks Generation for Vision-Language-Action Models},
pdfauthor={Xiaojie Zhang, Qichen Tan, Jinghao Zhou, Pengfei Zhang, Ziyi Liu, Zhijun Li},
pdfsubject={Action chunk generation and selective history guidance for vision-language-action models}}
\titleformat{\section}{\Large\sffamily\bfseries\color{ink}}{\color{linkblue}\thesection}{.65em}{}
\titleformat{\subsection}{\large\sffamily\bfseries\color{ink}}{\thesubsection}{.65em}{}
\titlespacing*{\section}{0pt}{2.1ex plus .6ex minus .3ex}{.65ex}
\titlespacing*{\subsection}{0pt}{1.65ex plus .4ex minus .25ex}{.45ex}
\newcommand{\aff}[1]{\textsuperscript{#1}}
\DeclareCaptionFont{covercaption}{\fontsize{9.55}{11.7}\selectfont}
\newcommand{\coversans}{\fontfamily{SourceSansPro-TLF}\selectfont}
\newcommand{\schoolaffiliation}[4]{%
  \mbox{\aff{#1}\,\href{#2}{%
    \raisebox{-.6pt}{#3}%
    \hspace{.28em}\textcolor{quiet}{#4}}}}
\fancypagestyle{cover}{\fancyhf{}\fancyfoot[C]{\small\color{quiet}\thepage}}
\begin{document}
\thispagestyle{cover}
\noindent\href{https://insightos.ai/}{\includegraphics[height=23.5pt]{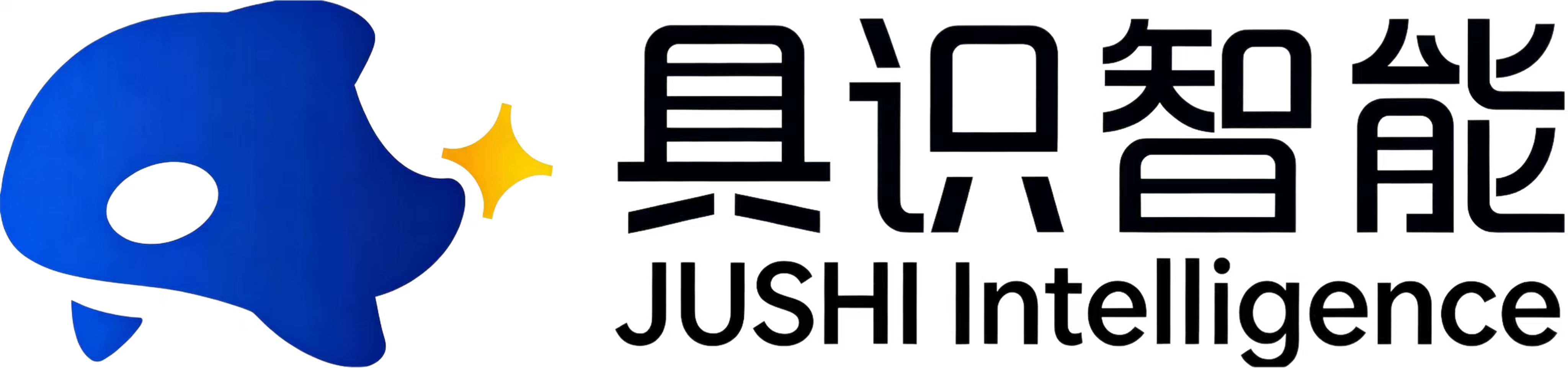}}\par
\vspace{16pt}
{\noindent\coversans\fontseries{sb}\fontsize{14.5}{17.4}\selectfont
\color{coverink}\mbox{Consecutive Action Chunks Generation for Vision-Language-Action Models}\par}
\vspace{7pt}{\color{rulegray}\hrule height .45pt}
\vspace{8pt}
{\noindent\coversans\fontseries{sb}\fontsize{9.6}{12}\selectfont\color{coverink}%
Xiaojie Zhang\aff{1}, Qichen Tan\aff{2,\textdagger}, Jinghao Zhou\aff{1},
Pengfei Zhang\aff{3,1}, Ziyi Liu\aff{2}, Zhijun Li\aff{1,\textdagger}\par}
\vspace{3pt}
{\noindent\fontsize{9.25}{11.5}\selectfont\color{quiet}%
\schoolaffiliation{1}{https://en.hit.edu.cn/}{\includegraphics[height=7.2pt]{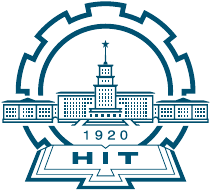}}{Harbin Institute of Technology}\qquad
\schoolaffiliation{2}{https://www.suda.edu.cn/}{\includegraphics[height=7.2pt]{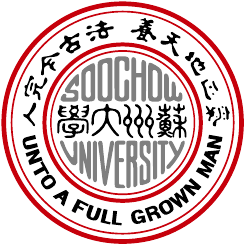}}{Soochow University}\qquad
\mbox{\aff{3}\,\href{https://insightos.ai/}{\textcolor{quiet}{Jushi Intelligence (insightos.ai)}}}\par}
\vspace{3.5pt}
{\noindent\fontsize{9}{11}\selectfont\color{quiet}%
First author\enspace
\href{mailto:25B903126@stu.hit.edu.cn}{\nolinkurl{25B903126@stu.hit.edu.cn}} (Xiaojie Zhang)\\
\aff{\textdagger}Corresponding authors\enspace
\href{mailto:qctan@suda.edu.cn}{\nolinkurl{qctan@suda.edu.cn}} (Qichen Tan)\quad
\href{mailto:lizhijun_os@hit.edu.cn}{\nolinkurl{lizhijun_os@hit.edu.cn}} (Zhijun Li)\par}
\vspace{4pt}
{\noindent\fontsize{10.2}{12}\selectfont
\href{https://sunny-udp-658.github.io/Consecutive-Action-Chunks-Project/}{\raisebox{-.65pt}{\includegraphics[height=9.25pt]{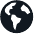}}\hspace{3pt}Project Page}%
\hspace{.85em}\textcolor{quiet}{\textbar}\hspace{.85em}%
\href{https://github.com/sunny-udp-658/Consecutive-Action-Chunks}{\raisebox{-.65pt}{\includegraphics[height=9.25pt]{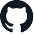}}\hspace{3pt}Code}\par}
\vspace{7pt}
\begin{tcolorbox}[width=\linewidth,colframe=abstractfill,colback=abstractfill,
  boxrule=0pt,arc=6pt,outer arc=6pt,boxsep=0pt,left=13pt,right=13pt,
  top=10pt,bottom=11pt,before skip=0pt,after skip=0pt]
{\coversans\fontseries{sb}\fontsize{8.1}{10}\selectfont\color{quiet}\textls[130]{ABSTRACT}\par}
\vspace{4.5pt}
{\noindent\color{coverink}\fontsize{10.3}{12.8}\selectfont Vision-language-action (VLA) models widely adopt action chunking to capture temporal dependencies in action sequences. However, current VLA models do not explicitly account for continuity between successive action chunks. Conditioned on the same multimodal context, the action expert can generate different action chunks. Consequently, resampling at successive replanning steps may produce action chunks that are incompatible with the ongoing motion, introducing abrupt transitions at chunk boundaries and potentially leading to task failure. To address this issue, we introduce an Attention-based Dispersion Predictor (ADP) and a History-conditioned Reference Predictor (HRP) for selective history guidance. We find that attention patterns in selected heads of the action expert can predict the dispersion of action chunks sampled under the same multimodal context. ADP estimates this dispersion from a single ordinary inference. When predicted dispersion is high, HRP predicts a reference chunk conditioned on the current context and execution history. We select the closest match from multiple VLA-generated action chunks to improve cross-chunk continuity. Our method improves the average success rate of the $\pi_{0.5}$ baseline from 97.2\% to 98.4\% across the four LIBERO suites.
On two real-world manipulation tasks, it increases the average success rate from 60\% to 78\%.
\par}
\end{tcolorbox}
\vspace{17pt}
{\captionsetup{font=covercaption,margin=6pt,labelfont={sf,bf,color=coverink}}{\centering\captionsetup{hypcap=false,skip=5pt}
    \includegraphics[width=\linewidth,height=258pt,keepaspectratio]{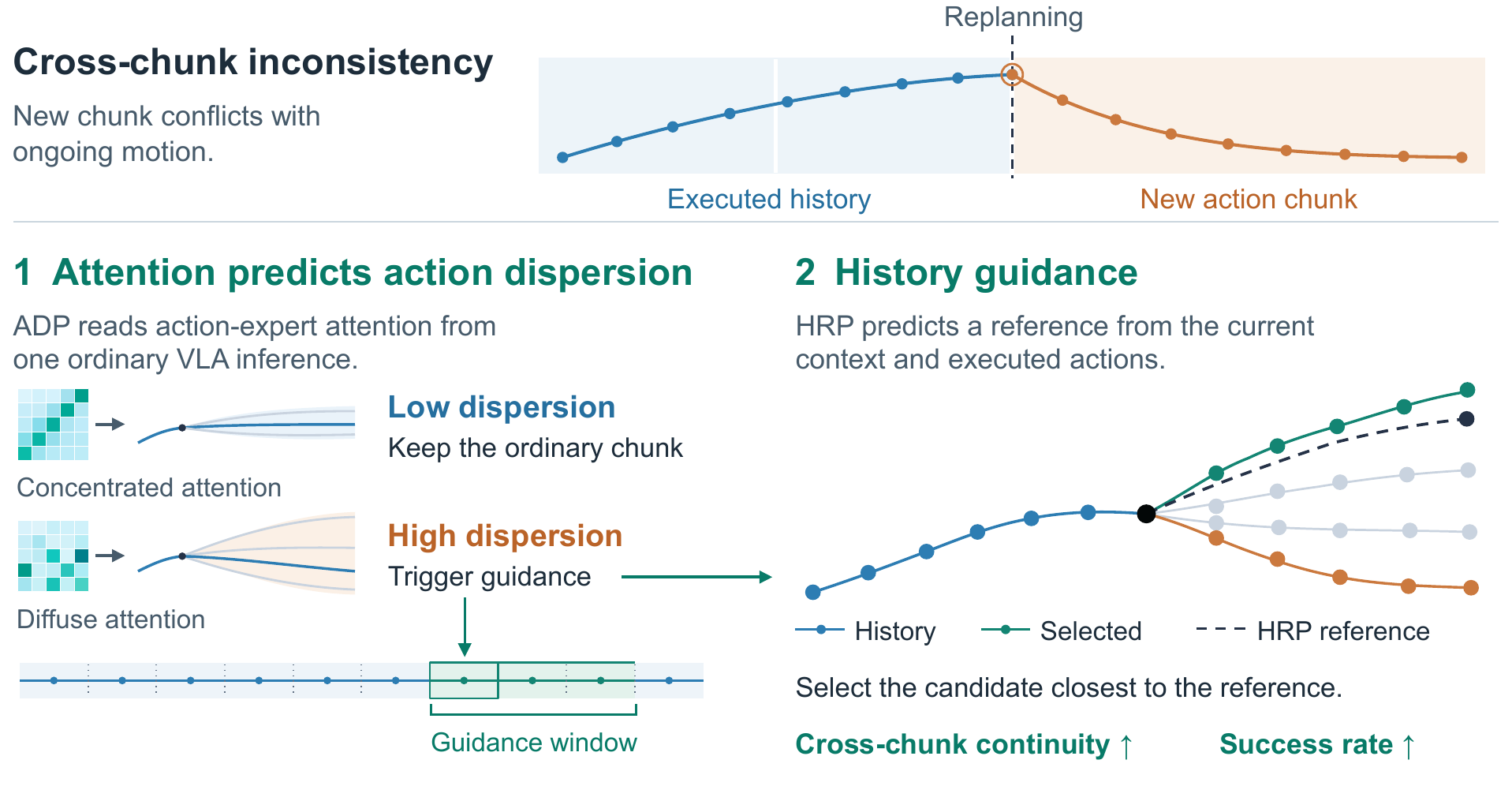}
    \captionof{figure}{\textbf{Attention-triggered history guidance.}
    Replanning may produce chunks that conflict with ongoing motion.
    (1) Attention from a single ordinary VLA inference predicts action dispersion, without extra sampling for detection.
    (2) High predicted dispersion triggers history-guided candidate selection to improve cross-chunk continuity.}
    \label{fig:teaser}
\par}
}
\clearpage
\section{Introduction}
\label{sec:intro}

Vision-language-action (VLA) models integrate visual perception, language understanding, and action generation to support general-purpose robotic manipulation~\cite{physicalintelligence2025pi05,black2025pi0,zitkovich2023rt2,kim2025openvla,zhao2025cotvla,li2026trmvla}.
Many policies generate a chunk of future actions~\cite{kim2025oft,pertsch2025fast,wu2025afforddp}, with receding-horizon variants executing a prefix before replanning from updated observations~\cite{chi2023diffusionpolicy,zhao2023act}.
This receding-horizon execution strategy improves interaction efficiency. However, it also creates a continuity requirement that a newly generated chunk should remain compatible with the motion that the robot has already executed.
When a policy replans, the new chunk may prescribe a different continuation from the ongoing motion.
Such a mismatch can introduce abrupt changes at chunk boundaries, disturb object interactions, and compromise task execution.
Existing approaches have addressed temporal smoothing or continuity constraints in different ways, including temporal ensembling and the preservation or refinement of committed actions~\cite{black2025rtc,fang2026potr,zhan2026seam,zhao2023act,park2026acg}.
Nevertheless, selecting a suitable continuation remains challenging when multiple plausible actions are consistent with the current observation~\cite{lee2024vqbet} but differ in their compatibility with the actual execution history.

Prior work has improved VLA execution from several complementary perspectives.
Adaptive execution-horizon methods, such as Adaptive Action Chunking (AAC) and AutoHorizon, use action entropy or action self-attention to adapt how many actions are executed before replanning~\cite{liang2026aac,wang2026autohorizon}.
These methods primarily determine \textit{when to replan}.
A separate line of work improves cross-chunk consistency by constraining or guiding the generation process: Real-Time Chunking (RTC) preserves committed actions through inpainting~\cite{black2025rtc}, while POTR and SEAM develop further inference-time guidance for continuity~\cite{fang2026potr,zhan2026seam}; Legato instead learns continuation behavior during training~\cite{liu2026legato}.
Test-time candidate-selection and verification methods provide another relevant direction.
BID combines backward coherence with prior predictions and forward contrast~\cite{liu2025bid}. PTP evaluates candidates through consistency with reconstructed past actions~\cite{villasevil2025ptp}. RoboMonkey uses a learned VLM verifier~\cite{kwok2025robomonkey}, and VeriVLA uses cross-sample variation to trigger verification before ranking candidates by predicted task progress~\cite{sun2026verivla}.
These methods establish the importance of adaptive execution, history-aware generation, and candidate evaluation.
However, they leave open a complementary question addressed in this work: \textit{Can the conditional dispersion of a flow-based VLA be predicted from a single ordinary inference, and can that prediction selectively trigger candidate selection guided by the actions actually executed?} Our goal is not to replace horizon adaptation or existing continuity constraints, but to complement them with a mechanism that predicts when alternative continuations warrant history-guided selection.

Our analysis suggests a relationship between action-expert attention patterns and conditional action dispersion.
At each observation in a rollout, we hold the multimodal context fixed and sample action chunks from different Gaussian initializations.
The resulting dispersion varies across the rollout, with higher values observed around grasping and placement (\cref{fig:chunk_disagreement_observation}).
At these stages, selected action-expert heads exhibit broader action-to-action attention than the near-diagonal patterns observed during movement (\cref{fig:attention_structure_observation}).
These observations motivate predicting conditional action dispersion using attention features from a single ordinary inference.

Based on these observations, we propose a selective history-guidance framework consisting of an \textit{Attention-based Dispersion Predictor (ADP)} and a \textit{History-conditioned Reference Predictor (HRP)}.
ADP estimates conditional action dispersion using selected attention features, task identity, and execution progress, without requiring additional VLA sampling for the triggering decision.
High predicted dispersion activates a short guidance window.
Within this window, HRP uses the current context and actual execution history to predict a reference continuation.
We then select, from the ordinary VLA output and additional candidates generated by the frozen policy, the candidate whose normalized arm actions are closest to this reference.
Thus, ADP determines when to intervene, while HRP guides which continuation to select.
Our contributions are summarized as follows.
\begin{itemize}
    \item We identify a predictive relationship between selected action-expert attention patterns and conditional action dispersion. Through controlled multi-sample analysis, we show that attention features from a single inference provide informative signals about the variability of action chunks generated under the same multimodal context.

    \item Building on this finding, we propose a selective history-guidance framework comprising an Attention-based Dispersion Predictor (ADP) and a History-conditioned Reference Predictor (HRP). ADP predicts action dispersion from a single ordinary VLA inference to determine when intervention is needed, while HRP leverages actual execution history to guide candidate selection from the frozen VLA policy, improving cross-chunk continuity without modifying the policy parameters.

    \item Extensive experiments on four LIBERO suites and two real-world manipulation tasks demonstrate consistent improvements in task execution performance. Further analyses validate the contribution of attention features to dispersion prediction and show reduced boundary jerk through history-guided candidate selection.
\end{itemize}

\Needspace{6\baselineskip}
\section{Related Work}
\label{sec:related_work}

\subsection{Adaptive Execution and Uncertainty}

Adaptive execution methods determine how long a robot should act before replanning. Adaptive Action Chunking (AAC) estimates action entropy from sampled chunks to adapt the execution length~\cite{liang2026aac}, while AutoHorizon uses action self-attention to estimate execution horizons for flow-based VLAs~\cite{wang2026autohorizon}. These methods primarily regulate the timing of replanning. Related work also uses variation across generated actions as a signal for test-time decision-making: VeriVLA detects within-chunk variation and cross-sample variance from two sampled chunks before evaluating candidates with a latent world model~\cite{sun2026verivla}. Runtime monitors use temporal consistency, internal policy features, and uncertainty signals to detect potential failures~\cite{agia2025sentinel,gu2025safe,romer2025fiper,xu2025faildetect}. In contrast, our ADP predicts conditional action-sample dispersion from selected action-expert attention features extracted during a single ordinary inference. Its prediction is used to decide when history-guided selection should be activated, rather than to directly determine the execution horizon or task progress.

\subsection{History-Aware Cross-Chunk Continuity}

A number of methods support temporally consistent action generation by incorporating previous predictions or executed actions~\cite{liu2024diffcontrol,li2026optimusvla}. ACT temporally ensembles overlapping predictions~\cite{zhao2023act}, whereas RTC preserves committed actions through inpainting during asynchronous execution~\cite{black2025rtc}. POTR refines inference-time guidance with prior-corrected weights and an orthogonal trust region~\cite{fang2026potr}, and SEAM steers flow integration toward the unexecuted tail of a previous chunk~\cite{zhan2026seam}. Legato takes a training-time approach by learning continuation behavior for flow-based policies~\cite{liu2026legato}. These methods improve continuity through prediction aggregation, constraints on generation, flow steering, or learned continuation. Temporal context or memory also supports history-aware action generation~\cite{xiao2026avavla,wei2026cyclemanip,shi2026memoryvla,koo2026hamlet}. Our approach instead retains the frozen policy's generated candidates and uses a history-conditioned reference to guide candidate selection selectively, without directly modifying the policy's generative process.

\subsection{Test-Time Candidate Selection and Verification}

Candidate-selection methods use past-action consistency or learned evaluators to choose among generated actions. BID combines backward coherence with prior decisions and forward contrast during guided sampling~\cite{liu2025bid}, while PTP trains a long-context diffusion policy to reconstruct past actions and predict future actions, using reconstruction consistency for test-time self-verification~\cite{villasevil2025ptp}. RoboMonkey ranks sampled proposals with a learned VLM verifier~\cite{kwok2025robomonkey}, whereas VeriVLA uses a latent world model to rank candidates by predicted task progress after triggering verification from action variation~\cite{sun2026verivla}. Different from these approaches, our framework uses HRP to predict a reference continuation conditioned on the current context and actions actually executed; candidates are selected by their distance to this reference. Combined with ADP, this selection is activated only when single-inference attention features indicate high conditional dispersion.

\section{Method}
\label{sec:method}

\subsection{Preliminaries}
\label{sec:problem}

\paragraph{Conditional action generation.}
Flow matching has been developed for efficient robot action generation, including consistency-based policies such as ManiFlow and FlowPolicy~\cite{yan2025maniflow,zhang2025flowpolicy}.
At replanning step $t$, the multimodal context is
$c_t=(I_t,\ell,q_t)$, where $I_t$ is the visual observation,
$\ell$ is the language instruction, and $q_t$ is the robot
proprioceptive state. Given an independently sampled Gaussian noise
chunk $\epsilon_t\sim\mathcal{N}(0,I)$, the VLA policy based on flow matching~\cite{lipman2023flowmatching}
generates
\begin{equation}
    A_t=\Phi_\theta(c_t,\epsilon_t),
    \label{eq:conditional_generation}
\end{equation}
where $A_t\in\mathbb{R}^{P\times d}$ contains $P$ future actions.
The controller executes the first $E\leq P$ actions and replans
from the updated context.

For a fixed context $c_t$, different noise initializations can
produce different action chunks. Given $M$ samples
$\{A_t^{(m)}\}_{m=1}^{M}$, let $x_t^{(m)}$ denote the flattened,
normalized arm-action channels of sample $m$. We define conditional
arm-action dispersion as
\begin{equation}
    \mu_t=\frac{1}{M}\sum_{m=1}^{M}x_t^{(m)},\quad
    D_t=\frac{1}{M}\sum_{m=1}^{M}
    \left\|x_t^{(m)}-\mu_t\right\|_2^2.
    \label{eq:dispersion}
\end{equation}
$D_t$ measures variability among action continuations generated
under the same multimodal context.
We use $D_t$ as a proxy for the risk of cross-chunk discontinuity. When candidate chunks differ substantially, replanning may be more likely to generate a continuation that is inconsistent with previously executed actions.

\paragraph{Action-expert attention.}
The $\pi_{0.5}$ policy couples a pretrained vision-language backbone
with a transformer-based action expert. At layer $l$ and head $h$,
action queries attend to context and action keys:
\begin{equation}
 W^{l,h}=
 \operatorname{softmax}\left(
 \frac{U_A^{l,h}[K_C^l;K_A^l]^\top}{\sqrt{d_h}}+M
 \right),
 \label{eq:joint_attention}
\end{equation}
where $U_A^{l,h}$ denotes action queries, $K_C^l$ and $K_A^l$
denote context and action keys, $d_h$ is the query/key dimension,
and $M$ is the attention mask. We denote the action-query to
action-key block by $R^{l,h}\in\mathbb{R}^{P\times P}$.

\subsection{Attention and Action Dispersion}
\label{sec:observation}

\begin{figure}[!htbp]
    \centering
    \includegraphics[width=.98\linewidth]{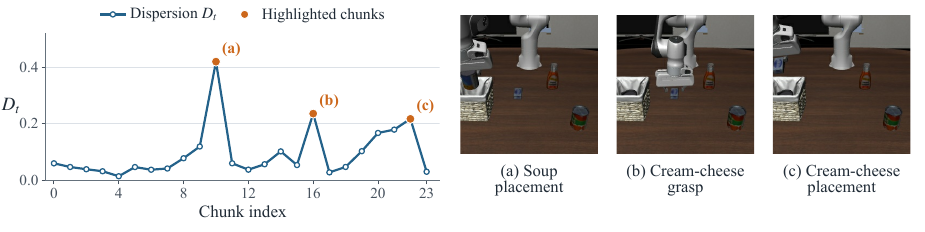}
    \caption{\textbf{Localized action dispersion along a LIBERO rollout.}
    The task is to place alphabet soup and cream cheese in a basket.
    At each observation, $D_t$ is computed from 20 complete normalized arm-action chunks generated with different Gaussian initializations under the same context.}
    \label{fig:chunk_disagreement_observation}
\end{figure}

\paragraph{Action dispersion varies across task stages.}
We examine how candidate action chunks vary along a rollout.
At each replanning step, we fix the context $c_t$, generate ${20}$
action chunks from independent Gaussian initializations, and
compute their dispersion $D_t$. As illustrated in
Fig.~\ref{fig:chunk_disagreement_observation}, dispersion remains
relatively low during much of the rollout, with pronounced peaks
around grasping and placement. Candidate chunks are similar at
most steps, with greater variation around object interactions.

\begin{figure}[!htbp]
    \centering
    \includegraphics[width=.98\linewidth]{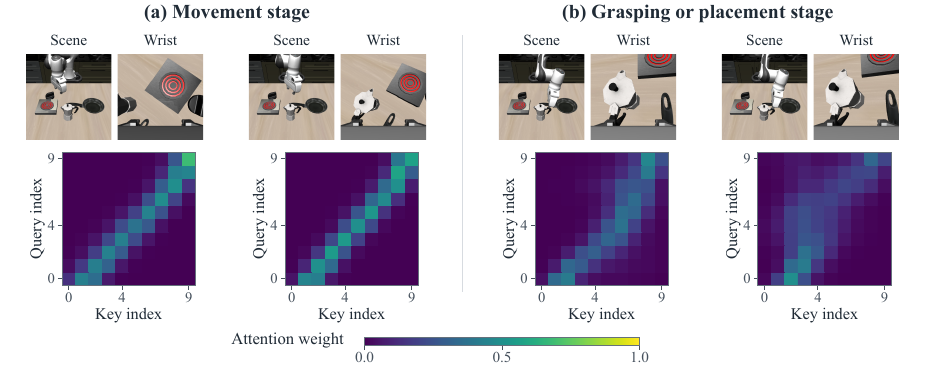}
    \caption{\textbf{Action-attention patterns across task stages.}
    Row-normalized action-to-action attention from the same head in one rollout, with synchronized camera views.}
    \label{fig:attention_structure_observation}
\end{figure}

\paragraph{Selected attention patterns reflect task stages.}
We also observe changes in the action-to-action attention of
selected action-expert heads as the task progresses. To visualize
these patterns, we normalize each row of the attention block $R^{l,h}$:
\begin{equation}
 r_i^{l,h}=\sum_{j=1}^{P}R_{ij}^{l,h},\qquad
 Q_{ij}^{l,h}=\frac{R_{ij}^{l,h}}{r_i^{l,h}}.
 \label{eq:row_normalized_attention}
\end{equation}
During movement, attention tends to concentrate in a narrow band
around the diagonal, with action queries attending mainly to
nearby action positions. Around grasping or placement, this
concentration becomes less pronounced, and attention extends
farther from the diagonal. Figure~\ref{fig:attention_structure_observation}
illustrates this transition in the same head as the robot moves
toward an object and makes contact during grasping. These patterns
indicate that selected attention heads reflect changes in task stage.

Together, these observations suggest that selected attention
patterns may carry information about action dispersion. This
motivates predicting the dispersion of candidate action chunks
from attention obtained in a single VLA inference.

\subsection{Attention-based Selective History Guidance}
\label{sec:adp}
\label{sec:history_guidance}

\begin{figure}[!htbp]
    \centering
    \includegraphics[width=\textwidth]{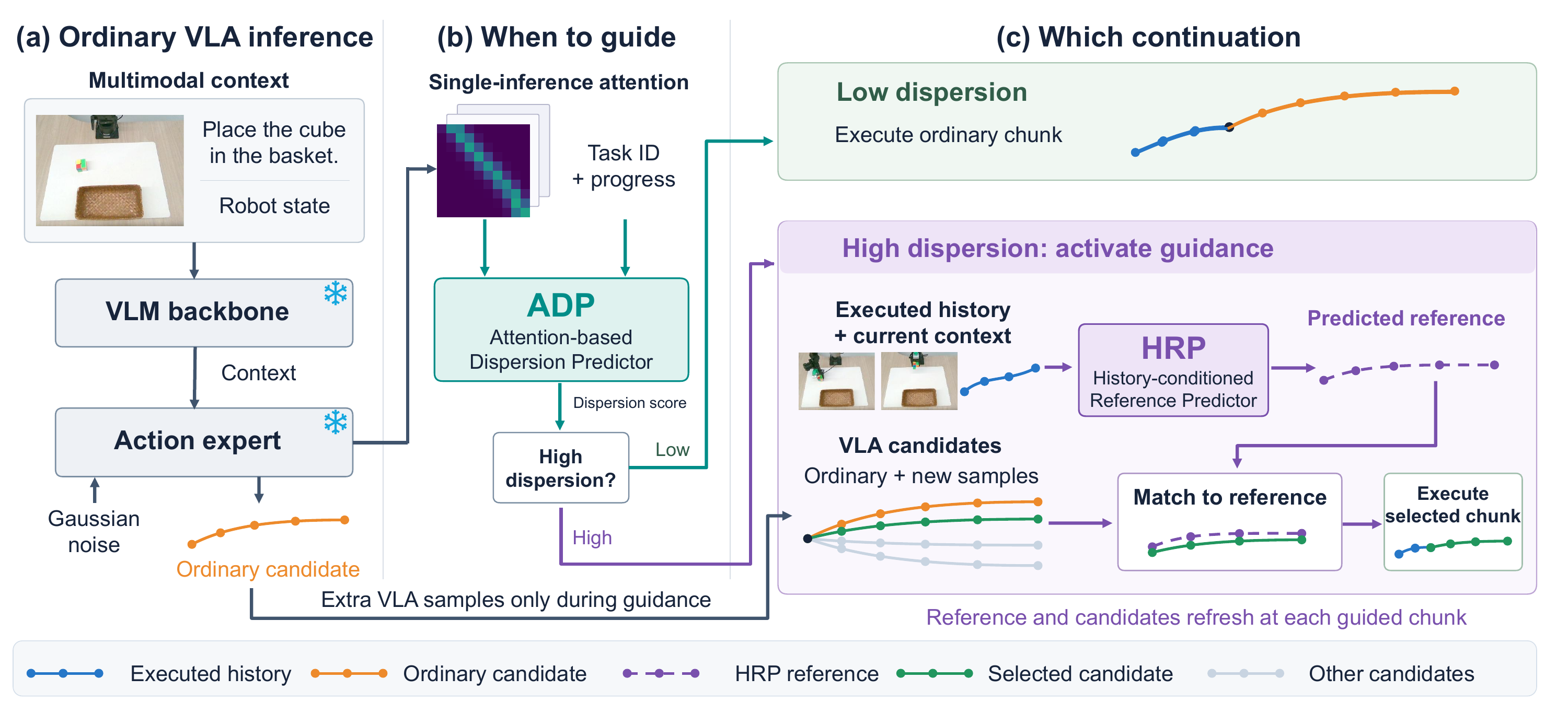}
    \caption{\textbf{Overview of attention-based selective history guidance.}
    ADP predicts action dispersion from selected attention heads in a single VLA inference.
    High predicted dispersion triggers history guidance.
    HRP uses executed-action history to predict a reference for candidate selection, promoting cross-chunk continuity.
    Dashed curves denote HRP references; trajectories are schematic.}
    \label{fig:method_overview}
\end{figure}

As illustrated in Fig.~\ref{fig:method_overview}, our method consists of
two modules: the Attention-based Dispersion Predictor (ADP) and the
History-conditioned Reference Predictor (HRP). During VLA inference,
ADP uses attention features to predict action dispersion under the
current context. When the predicted dispersion is low, the current
action chunk is executed directly. When it is high, HRP predicts a
reference action chunk from the execution history. We then generate
additional candidate chunks under the same context and execute the
candidate closest to the reference.

\paragraph{Attention-based Dispersion Predictor (ADP).}
ADP estimates conditional action dispersion from selected action-expert
heads. For each head, we encode both the raw attention block $R^{l,h}$ and
its row-normalized counterpart $Q^{l,h}$. We augment these matrices with
row-wise attention mass, entropy, and moments of the offset from the
diagonal. These features describe both the attention allocated to action
tokens and its distribution across action positions. Concatenating the
head features gives $f_{\mathrm{attn},t}$. We append a one-hot task encoding
$e_{k(t)}$ and normalized execution progress $p_t$:
\begin{equation}
 z_t=\operatorname{Concat}
 \left(f_{\mathrm{attn},t},e_{k(t)},p_t\right).
 \label{eq:adp_input}
\end{equation}
A lightweight MLP ensemble $G_\psi$ predicts log action dispersion:
\begin{equation}
 \widehat y_t=G_\psi(z_t)\approx\log_{10}D_t.
 \label{eq:adp_prediction}
\end{equation}
We supervise ADP with dispersion labels computed offline from multiple VLA
samples under fixed contexts. At deployment, its input comes from the
ordinary candidate's inference. A calibration function $C$ maps the
prediction to a percentile score, which determines whether to activate
history guidance:
\begin{equation}
 s_t=C(\widehat y_t),\qquad
 b_t=\mathbb{I}[s_t>\eta_{k(t)}],
 \label{eq:adp_trigger}
\end{equation}
where $\eta_{k(t)}$ is the threshold for the current task.

\paragraph{History-conditioned Reference Predictor (HRP).}
HRP provides a continuation reference for candidate selection. It combines
visual and language features from the frozen VLM backbone with the robot
state and the history of executed actions. We encode past actions using
the VLA's action projection and augment them with temporal action
differences. Observation and action representations form an interleaved
sequence processed by a causal Transformer. The representation at the
current observation integrates the current context with preceding
observations and executed actions, yielding a reference chunk:
\begin{equation}
 \widehat A_t=H_\omega(c_{0:t},A_{0:t-1}^{\mathrm{exec}}).
 \label{eq:hrp}
\end{equation}
The reference and candidate chunks share the VLA's normalized action
coordinates. When guidance is active, we retain the ordinary candidate
$A_t^{(0)}$ and draw $K-1$ additional candidates under the same context.
Let $\bar A_t^{(j)}$ denote normalized candidate $j$, and let
$\Pi_{\mathrm{arm}}$ extract its arm-action channels. Our candidate
selection criterion minimizes the mean squared deviation from the
reference over the arm-action channels:
\begin{equation}
 \begin{aligned}
 d_t^{(j)}&=\frac{1}{P d_{\mathrm{arm}}}
 \left\|\Pi_{\mathrm{arm}}
 \left(\bar A_t^{(j)}-\widehat A_t\right)\right\|_F^2,\\
 j^\star&=\arg\min_{0\leq j<K}d_t^{(j)}.
 \end{aligned}
 \label{eq:candidate_selection}
\end{equation}

\begin{algorithm}[!htbp]
\caption{Attention-based Selective History Guidance}
\label{alg:selective_history_guidance}
\begin{algorithmic}[1]
\Require VLA $\pi_\theta$, ADP $G_\psi$, HRP $H_\omega$,
calibration $C$, thresholds $\eta_k$, candidate count $K$,
window length $B$, initial history length $W$
\State Initialize executed history and $r\gets0$
\For{each replanning step $t=0,1,\ldots$}
    \State Observe $c_t$; generate ordinary candidate $A_t^{(0)}$
    \If{$r=0$ and $t\geq W$}
        \State Extract $z_t$ from the ordinary inference
        \State $s_t\gets C(G_\psi(z_t))$
        \If{$s_t>\eta_{k(t)}$}
            \State $r\gets B$
        \EndIf
    \EndIf
    \If{$r>0$}
        \State $\widehat A_t\gets H_\omega(c_{0:t},A_{0:t-1}^{\mathrm{exec}})$
        \State Generate $K-1$ additional VLA candidates
        \State Select $j^\star$ by Eq.~\eqref{eq:candidate_selection}
        \State Execute the first $E$ actions of $A_t^{(j^\star)}$
        \State $r\gets r-1$
    \Else
        \State Execute the first $E$ actions of $A_t^{(0)}$
    \EndIf
    \State Append the observed context and executed actions to history
\EndFor
\end{algorithmic}
\end{algorithm}

Algorithm~\ref{alg:selective_history_guidance} summarizes the main
procedure of our method. \textit{Implementation and training details for ADP
and HRP, along with gate calibration, are available in the Supplementary Material.}

\section{Experiments}

\label{sec:experiments}

\subsection{Experimental Setup}

\label{sec:experiment_setup}
\label{sec:simulation_benchmark}
\label{sec:simulation_evaluation}

\noindent\textbf{Benchmark.}
We evaluate on LIBERO~\cite{liu2023libero}, a simulation benchmark for language-conditioned robot manipulation designed to study knowledge transfer in lifelong learning.
Built on robosuite, LIBERO provides procedurally generated tasks and human-teleoperated demonstrations.
Our evaluation covers four suites with 10 tasks each: Spatial varies spatial relationships among a shared set of objects; Object varies the objects to be manipulated; Goal varies task objectives while keeping objects and their spatial configurations fixed; and Long comprises the 10 long-horizon tasks from LIBERO-100, involving multiple manipulation steps.
These suites cover spatial reasoning, object recognition, goal-conditioned behavior, and extended task execution.

\noindent\textbf{Evaluation protocol and metrics.}
All methods use the same $\pi_{0.5}$ checkpoint~\cite{physicalintelligence2025pi05} and are evaluated on LIBERO-Spatial, Object, Goal, and Long.
We run $50$ trials per task ($500$ per suite and $2{,}000$ in total) and report the success rate (SR) for each suite and their unweighted mean (Avg. SR).
All model weights remain fixed during evaluation.

\noindent\textbf{Baselines and implementation.}
We compare our method with two fixed-horizon baselines ($E=P$ and $E=P/2$), AAC~\cite{liang2026aac}, AutoHorizon~\cite{wang2026autohorizon}, RTC~\cite{black2025rtc}, VeriVLA~\cite{sun2026verivla}, and RoboMonkey~\cite{kwok2025robomonkey}.
We implement RTC synchronously without simulated inference delay: each $10$-action chunk is executed for five steps, and the remaining five actions provide a soft prefix constraint for generating the next chunk.
AAC and AutoHorizon use their official code configurations. VeriVLA and RoboMonkey follow the VeriVLA settings.
For our method, we use prediction and execution horizons of $10$ actions and $10$ flow steps ($P=E=F=10$).
After $W=2$ replanning steps ($20$ actions) of history collection, ADP triggers history guidance for $B=3$ consecutive chunks.
During guidance, we select from $K=10$ VLA-generated candidates, including the ordinary output, using an HRP reference conditioned on the current observation and execution history.
The reference and candidates are updated for each guided chunk; outside these windows, the policy executes its ordinary output.

\subsection{Quantitative Results}

\label{sec:quantitative_analysis}

\label{sec:simulation_experiments}

\begin{table}[!htbp]
    \centering
    \caption{Success rates (\%) on LIBERO with $\pi_{0.5}$.
    Best results are bold; second-best are underlined.}
    \label{tab:libero_main}
    \small
    \setlength{\tabcolsep}{2pt}
    \begin{tabular*}{\columnwidth}{@{\extracolsep{\fill}}l*{5}{c}@{}}
        \toprule
        Method & Spatial & Object & Goal & Long & Avg. SR \\
        \midrule
        Fixed ($E=P$) & 98.2 & 98.8 & 98.0 & 93.6 & 97.2 \\
        Fixed ($E=P/2$) & 98.5 & 98.7 & \underline{98.1} & 92.5 & 97.0 \\
        AAC (CVPR 26') & \textbf{99.1} & \underline{99.2} & 98.0 & 95.2 & \underline{97.9} \\
        AutoHorizon (ECCV 26') & 98.2 & 98.4 & 97.0 & \underline{95.8} & 97.4 \\
        RTC (NeurIPS 25') & 97.8 & 98.2 & \textbf{98.6} & 93.6 & 97.1 \\
        VeriVLA (arXiv 26') & 98.8 & 98.8 & \textbf{98.6} & 94.0 & 97.6 \\
        RoboMonkey (CoRL 25') & 98.6 & 99.0 & 97.6 & 94.0 & 97.3 \\
        \midrule
        \textbf{Ours} & \underline{99.0} & \textbf{99.6} & 98.0 & \textbf{97.0} & \textbf{98.4} \\
        \bottomrule
    \end{tabular*}
\end{table}

\paragraph{Comparison with existing methods.}
\label{sec:comparisons}
With the same $\pi_{0.5}$ backbone, our method achieves the highest average SR of $98.4\%$, exceeding the strongest competing method, AAC, by $0.5\%$ (\cref{tab:libero_main}).
It achieves the best results on Object and Long while remaining competitive on Spatial and Goal.
The largest advantage is on Long, where our method reaches $97.0\%$, outperforming the best baseline, AutoHorizon, by $1.2\%$ and the full-horizon fixed baseline by $3.4\%$.

Long combines multiple dependent manipulation stages, where a discontinuity at one chunk boundary can affect subsequent subgoals.
Coherent continuation across repeated replanning steps is therefore particularly important.
ADP uses attention from the ordinary inference to trigger guidance when predicted dispersion is high.
HRP supplies a reference conditioned on the current context and executed-action history, promoting candidate continuations consistent with ongoing motion.
Guidance spans three consecutive chunks, with the reference updated at each replan, while ordinary execution is retained outside triggered windows.
The larger gain on Long is consistent with this combination of selective intervention and history-conditioned continuation.
The Long-suite ablations (\cref{tab:libero_ablation}) support both choices: selective triggering outperforms guidance at every chunk, and the learned reference outperforms random selection or using the previous chunk as the reference.

\begin{figure}[!htbp]
    \centering
    \begin{minipage}[t]{.485\linewidth}
        \vspace{0pt}
        \captionsetup{type=figure}
        \centering
        \includegraphics[width=\linewidth]{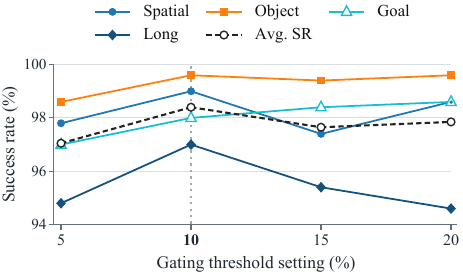}
        \caption{LIBERO gating threshold sensitivity. The threshold setting is the upper-tail percentage used for calibration ($10\%$: $90$th percentile).}
        \label{fig:gating_sensitivity}
    \end{minipage}\hfill%
    \begin{minipage}[t]{.485\linewidth}
        \vspace{0pt}
        \captionsetup{type=figure}
        \centering
        \includegraphics[width=\linewidth]{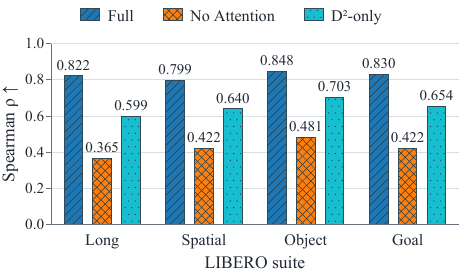}
        \caption{Attention-feature ablation for ADP trained with conditional action dispersion labels.}
        \label{fig:attention_ablation}
    \end{minipage}
\end{figure}

\paragraph{Sensitivity to the gating threshold.}
\label{sec:further_analysis}
\Cref{fig:gating_sensitivity} evaluates the calibration upper-tail fraction $\beta\in\{5\%,10\%,15\%,20\%\}$.
Increasing $\beta$ lowers the calibration threshold and makes the triggering criterion more permissive.
Across these settings, average SR varies by $1.35\%$ and reaches its maximum of $98.4\%$ at $\beta=10\%$.
Long exhibits the largest variation, spanning $2.4\%$: its performance peaks at the same setting and declines as the gate is further relaxed.
Goal improves with larger $\beta$, indicating that the preferred gate selectivity differs across suites.
These results show that relaxing the gate does not yield uniform performance gains.
They support $\beta=10\%$, corresponding to the 90th-percentile calibration threshold, as the default setting with the best overall performance among the tested configurations.

\begin{table}[!htbp]
    \centering
    \caption{Ablation results on LIBERO. Success rates are in percent; best results in each column are bold, and second-best are underlined.}
    \label{tab:libero_ablation}
    \small
    \setlength{\tabcolsep}{4pt}
    \begin{tabular*}{\textwidth}{@{\extracolsep{\fill}}lll*{5}{c}@{}}
        \toprule
        Method & Trigger policy & Candidate selection & Spatial & Object & Goal & Long & Avg. SR \\
        \midrule
        Ablation1 & -- & Ordinary output & 98.2 & 98.8 & \underline{98.0} & 93.6 & 97.2 \\
        Ablation2 & Random$^{\dagger}$ & HRP & 97.6 & \underline{99.2} & \underline{98.0} & 94.6 & 97.4 \\
        Ablation3 & Always$^{\ddagger}$ & HRP & \underline{98.4} & 99.0 & 97.2 & \underline{96.0} & \underline{97.7} \\
        Ablation4 & ADP & Uniform random & \textbf{99.0} & 99.0 & 97.6 & 94.4 & 97.5 \\
        Ablation5 & ADP & Previous executed chunk & 98.2 & \textbf{99.6} & \textbf{98.8} & 94.2 & \underline{97.7} \\
        \midrule
        \textbf{Ours} & ADP & HRP & \textbf{99.0} & \textbf{99.6} & \underline{98.0} & \textbf{97.0} & \textbf{98.4} \\
        \bottomrule
    \end{tabular*}
    \par\smallskip
    \begin{minipage}{\textwidth}
        \footnotesize
ADP indicates dispersion-based gating; HRP indicates selection using the history-conditioned reference. Ablation4 samples uniformly from all $K=10$ candidates.
$^{\dagger}$Random-trigger probabilities are calibrated per task and fixed during evaluation. $^{\ddagger}$Always triggering starts after warm-up.
    \end{minipage}
\end{table}

\paragraph{Ablation studies.}
\label{sec:ablations}
\Cref{tab:libero_ablation} evaluates the trigger policy and candidate-selection strategy.
Ablation1 (native $\pi_{0.5}$) executes ordinary policy outputs without correction.
Ablation2 retains HRP-guided selection but replaces ADP gating with a suite- and task-specific Bernoulli trigger.
Random triggers are sampled at replanning steps after the $20$-action warm-up, only when no three-chunk guidance window is active.
Trigger probabilities are calibrated on three initial states per task disjoint from evaluation to approximately match the full method's post-warm-up fraction of guided chunks.
Ablation3 retains HRP-guided selection and applies guidance at every chunk after warm-up.
Ablation4 and Ablation5 retain ADP gating but select candidates uniformly at random or use the previously executed chunk as the reference, respectively.

Combining ADP gating with HRP-guided selection yields $98.4\%$ average SR, exceeding Ablation1 by $1.2\%$ and Ablation2--Ablation5 by $0.7\%$--$1.0\%$.
On Long, the full method outperforms guidance at every chunk by $1.0\%$, while random candidate selection and the previous-chunk reference reduce SR by $2.6\%$ and $2.8\%$, respectively.
These results support combining selective triggering with a learned history-conditioned reference for long-horizon manipulation.

\subsection{ADP Prediction and Cross-Chunk Continuity}
\label{sec:adp_continuity}

\begin{table}[!htbp]
    \centering
    \caption{Test-set accuracy of ADP for $\pi_{0.5}$.}
    \label{tab:g3_prediction}
    \small
    \setlength{\tabcolsep}{4pt}
    \renewcommand{\arraystretch}{1.18}
    \begin{tabular*}{\columnwidth}{@{\extracolsep{\fill}}lccc@{}}
        \toprule
        Suite & Spearman $\rho\uparrow$ & $95\%$ CI & RMSE $\downarrow$ \\
        \midrule
        Spatial & 0.7993 & [0.7754, 0.8219] & 0.1658 \\
        Object  & 0.8476 & [0.8244, 0.8660] & 0.1806 \\
        Goal    & 0.8298 & [0.8057, 0.8509] & 0.1737 \\
        Long    & 0.8221 & [0.8019, 0.8391] & 0.1758 \\
        \bottomrule
    \end{tabular*}
\end{table}

\paragraph{ADP prediction quality.}
We first evaluate whether ADP can predict the conditional action
dispersion associated with a given multimodal context. For each
held-out demonstration, we collect the predicted dispersion and
the corresponding ground-truth label at every evaluation context.
The ground-truth label is computed by sampling 20 complete
10-step action chunks from independent Gaussian initializations
under the same fixed context, flattening their normalized
six-dimensional arm actions, and calculating the mean squared
deviation from the sample mean. We then apply $\log_{10}$ to this
dispersion value. For each demonstration, we compute Spearman's
rank correlation between the predicted and ground-truth
$\log_{10}$ dispersion over its contexts. The suite-level score
is the arithmetic mean of these per-demonstration correlations,
so each held-out demonstration contributes equally. This
demonstration-wise evaluation measures whether ADP correctly
ranks contexts by their conditional action dispersion, without
allowing longer demonstrations to dominate the metric.

Table~\ref{tab:g3_prediction} reports the results on the four
LIBERO suites. ADP achieves mean Spearman correlations of
0.7993 on Spatial, 0.8476 on Object, 0.8298 on Goal, and
0.8221 on Long. The consistently high correlations
across all four suites indicate that attention features from
a single ordinary inference provide strong predictive
information about the relative conditional dispersion of
alternative action chunks.

\paragraph{Attention-feature ablation.}
We next examine whether action-expert attention contributes
to ADP beyond task identity and execution progress. We compare
three predictors: \textit{Full}, which uses the complete
attention-based feature representation together with task
identity and execution progress; \textit{No Attention}, which
masks all attention inputs and retains only task identity and
execution progress; and \textit{D2-only}, which retains the
six head-wise $D^2$ statistics in addition to task identity
and execution progress. All variants use the same MLP
architecture, demonstration-level data split, dispersion
targets, ensemble protocol, loss,
optimizer, and training schedule. The \textit{No Attention}
and \textit{D2-only} variants are retrained from scratch
with the corresponding inputs masked during both training
and inference.

Figure~\ref{fig:attention_ablation} shows mean Spearman correlations of 0.799–0.848 for Full, compared with 0.365–0.481 for No Attention and 0.599–0.703 for D2-only. Full exceeds No Attention by 0.367–0.457 across suites, with paired 95\% confidence intervals excluding zero in every suite. These results show that
the attention features provide substantial predictive
information beyond task identity and execution progress.
The stronger performance of Full ADP over D2-only also
indicates that the predictive signal is not captured by
the six $D^2$ scalars alone.

\paragraph{Boundary-jerk reduction after history guidance.}
Finally, we examine guidance windows in 25 trajectories that succeeded with our method but failed with the original baseline.
We use all 35 complete paired windows contributed by 21 of these trajectories across seven tasks, each spanning one pre-trigger chunk and three subsequent chunks.
The uncorrected branch shares the executed prefix and starts from the same trigger state.
We compute end-effector translational jerk from executed Cartesian positions using third-order finite differences at a 0.05\,s interval.
Jerk at the three joins $B_1$, $B_2$, and $B_3$ is averaged within each event, then within each trajectory, with equal weights across trajectories.

Mean boundary jerk decreases from $5.395$ to $4.259$\,m/s$^3$ ($21.1\%$), with reductions of $11.7\%$, $29.3\%$, and $24.9\%$ at $B_1$, $B_2$, and $B_3$, respectively.
Improvements occur in 29 of 35 events and 17 of 21 contributing trajectories.
These results show that history guidance reduces boundary jerk, improving continuity between successive action chunks.

\subsection{Real-World Experiments}
\label{sec:real_world_experiments}

\begin{figure}[!htbp]
    \centering
    \includegraphics[width=.98\linewidth]{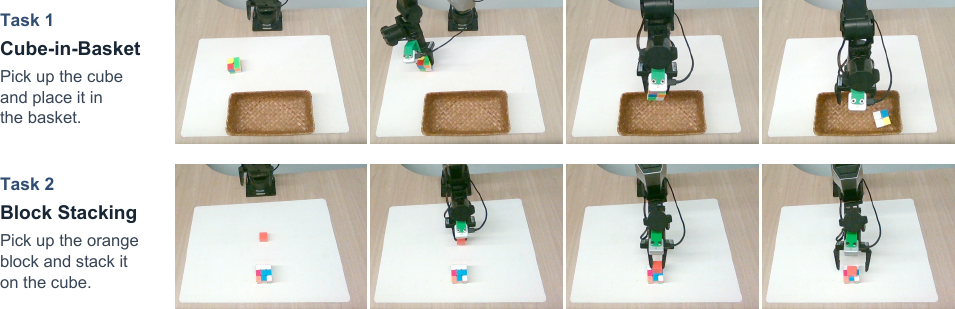}
    \caption{Real-world task execution: Cube-in-Basket (top) and Block Stacking (bottom). Frames are ordered chronologically from left to right.}
    \label{fig:real_world_tasks}
\end{figure}

\begin{table}[!htbp]
    \centering
    \caption{Success rates (\%) on real-world tasks.}
    \label{tab:real_world}
    \small
    \setlength{\tabcolsep}{5pt}
    \begin{tabular*}{\columnwidth}{@{\extracolsep{\fill}}l*{3}{c}@{}}
        \toprule
        Method & Cube-in-Basket & Block Stacking & Avg. \\
        \midrule
        $\pi_{0.5}$ (baseline) & {64.0} & {56.0} & {60.0} \\
        \textbf{Ours}          & {80.0} & {76.0} & {78.0} \\
        \bottomrule
    \end{tabular*}
\end{table}

\noindent\textbf{Setup.}
We evaluate our method on real-world tabletop manipulation using the right six-DoF arm and two-finger gripper of a Galaxea R1 Lite.
The seven-dimensional action space comprises six absolute joint target positions and a gripper open/close command.
Visual observations consist of main and wrist RGB views, each at a native resolution of $640\times480$.
We collect $100$ demonstration trajectories per task through leader-follower teleoperation and use these data to fine-tune $\pi_{0.5}$ with LoRA~\cite{hu2022lora}.
We compare our method with the $\pi_{0.5}$ baseline, evaluating each task over $50$ trials with varied initial object placements and reporting success rates.

\noindent\textbf{Tasks.}
We consider two tabletop tasks spanning object transport and precise placement (\cref{fig:real_world_tasks}).
\textbf{Task 1: Cube-in-Basket.} The robot grasps a Rubik's cube from the table, moves it above a brown basket, and releases it into the basket.
\textbf{Task 2: Block Stacking.} The robot grasps an orange block and places it on top of the cube before release.
This task imposes tighter placement constraints, as the block must be aligned with and supported by the cube's top surface.
Both tasks require the object to remain stably placed after gripper release.

\noindent\textbf{Results.}
\Cref{tab:real_world} shows that our method improves success rates on both tasks, raising the average from $60.0\%$ to $78.0\%$, an $18.0\%$ gain over the $\pi_{0.5}$ baseline.
This corresponds to a $45.0\%$ relative reduction in the average failure rate, from $40.0\%$ to $22.0\%$.
The improvement covers both object transport and precise placement, demonstrating more reliable task completion on the physical platform.

The gain is larger on Block Stacking ($20.0\%$) than on Cube-in-Basket ($16.0\%$).
Stacking requires accurate alignment with the cube and stable support after release, making final placement more constrained than release into a basket.
The larger gain on this task shows that the benefit extends to manipulation with tighter placement requirements.
\Cref{fig:real_world_tasks} illustrates our method executing the grasping, transport, and release stages of both tasks.
Together, these results extend the benefits of selective history guidance from simulation to physical manipulation with a fine-tuned VLA.

\FloatBarrier
\section{Conclusion}
\label{sec:conclusion}

We presented a selective history-guidance framework for improving
cross-chunk continuity in VLA policies. Our key finding is that
selected action-expert attention patterns provide predictive
information about conditional action dispersion, enabling ADP to
identify when history guidance is needed from a single ordinary
inference. HRP then predicts a reference continuation from the
current context and executed-action history to guide candidate
selection. Experiments show improvements on four LIBERO suites
and two real-world tasks, together with a 21.1\% reduction in
boundary jerk on selected guided trajectories. Future work will investigate generalization to unseen tasks and different VLA backbones, as well as more efficient candidate generation.

\par\FloatBarrier\medskip\phantomsection
\clearpage
\phantomsection\addcontentsline{toc}{section}{Supplementary Material}
{\sffamily\footnotesize\color{quiet}Consecutive Action Chunks\par}\vspace{3pt}
{\LARGE\bfseries\color{ink}Supplementary Material\par}\vspace{8pt}
\appendix
\setcounter{figure}{0}
\setcounter{table}{0}
\numberwithin{equation}{section}
\renewcommand{\theHfigure}{supp.\arabic{figure}}
\renewcommand{\theHtable}{supp.\arabic{table}}
\renewcommand{\theHequation}{supp.\arabic{section}.\arabic{equation}}
\renewcommand{\thesection}{S\arabic{section}}
\renewcommand{\thefigure}{S\arabic{figure}}
\renewcommand{\thetable}{S\arabic{table}}

\section{ADP Implementation and Training}
\label{sec:appendix}
\label{sec:training_adp}

\subsection{Attention features}

At deployment, we predict conditional dispersion from the action
expert's attention in a single ordinary inference. At layer $l$ and head $h$ of the
$\pi_{0.5}$ action expert, the $P$ action queries $U_A^{l,h}$ attend
jointly to the context keys $K_C^l$ and action keys $K_A^l$. The
resulting attention matrix is
\begin{equation}
 W^{l,h}=
 \operatorname{softmax}\left(
 \frac{U_A^{l,h}[K_C^l;K_A^l]^\top}{\sqrt{d_h}}
 +M_{\mathrm{attn}}\right),
 \label{eq:supp_joint_attention}
\end{equation}
where $[K_C^l;K_A^l]$ concatenates the keys along the token axis, $d_h$
is the query and key width, and $M_{\mathrm{attn}}$ is the additive
attention mask. We apply the softmax over keys for each query. The
Attention-based Dispersion Predictor (ADP) takes the action-key columns
of $W^{l,h}$ to form the raw block $R^{l,h}\in\mathbb{R}^{P\times P}$.
With $P=10$ actions per predicted chunk, we extract six blocks from the
third flow evaluation (zero-based index 2). Their zero-based
(layer, head) indices are $(15,5)$, $(16,1)$, $(17,0)$, $(17,3)$,
$(17,4)$, and $(17,6)$.

For each head, let $R$ denote its raw block and $r_i$ its $i$th row sum.
We define the row-normalized entries as $Q_{ij}=R_{ij}/r_i$ and the
signed offsets from the diagonal as $o_{ij}=(j-i)/(P-1)$. We concatenate
the feature groups in Table~\ref{tab:supp_adp_features} in the order
shown, evaluating $\log\max(Q_{ij},10^{-30})$ for the row entropy.
The six heads contribute $1{,}446$ features. We append a $10$-dimensional
suite-local task one-hot vector and the executed-action count divided
by $510$ to obtain a $1{,}457$-dimensional input.

\begin{table}[!htbp]
\centering
\caption{ADP features for each attention head with $P=10$.}
\label{tab:supp_adp_features}
\small
\setlength{\tabcolsep}{3pt}
\begin{tabular}{@{}llr@{}}
\toprule
Feature & Definition & Dim. \\
\midrule
$D^2$ statistic & $\sqrt{P^{-1}\sum_i m_{2,i}}$ & 1 \\
Raw block & $\operatorname{vec}(R)$ & 100 \\
Normalized block & $\operatorname{vec}(Q)$ & 100 \\
Row mass & $r_i=\sum_j R_{ij}$ & 10 \\
Row entropy & $-\sum_j Q_{ij}\log Q_{ij}/\log P$ & 10 \\
Second offset moment & $m_{2,i}=\sum_j Q_{ij}o_{ij}^2$ & 10 \\
First offset moment & $\sum_j Q_{ij}o_{ij}$ & 10 \\
\midrule
Total per head & & 241 \\
\bottomrule
\end{tabular}
\end{table}

\subsection{Conditional dispersion labels}

To construct a training target at replanning step $t$, we fix the
context $c_t=(I_t,\ell,q_t)$, comprising the visual observation,
language instruction, and robot state. We generate $M=20$ complete
action chunks of length $P=10$ from independent Gaussian initializations
using $F=10$ flow evaluations per sample. We flatten the first six
channels of each final chunk in the native normalized action
coordinates of $\pi_{0.5}$ to obtain $x_t^{(m)}\in\mathbb{R}^{60}$.
These coordinates use the checkpoint's quantile-based affine transform
$2(a-q_{0.01})/(q_{0.99}-q_{0.01}+10^{-6})-1$ for a physical command
$a$ in a valid channel. We measure conditional dispersion $D_t$ as the
mean squared Euclidean distance to the sample centroid $\mu_t$.
\begin{equation}
 \begin{aligned}
 \mu_t &= \frac{1}{M}\sum_{m=1}^{M}x_t^{(m)},\\
 D_t &= \frac{1}{M}\sum_{m=1}^{M}
       \left\|x_t^{(m)}-\mu_t\right\|_2^2.
 \end{aligned}
 \label{eq:supp_dispersion}
\end{equation}
We train on the log dispersion $y_t=\log_{10}\max(D_t,10^{-12})$.
To define gripper disagreement, we undo the native gripper
normalization and let $p_i$ be the fraction of samples with a
nonnegative physical gripper command at position $i$.
The auxiliary target $g_t=P^{-1}\sum_i 4p_i(1-p_i)$ averages sign
disagreement across the chunk. We use the arm prediction to drive the
gate in Eq.~\eqref{eq:supp_adp_trigger}.

\subsection{Architecture and optimization}

For each suite, we train an ensemble of three independently initialized
MLPs with hidden widths $128$ and $64$, GELU activations, and dropout
$0.1$. Each member uses a linear head for the standardized arm target
and a sigmoid head for the gripper target. We compute the training
statistics for input standardization and for centering and scaling the
arm target with equal weight per demonstration. We floor each input
standard deviation at $10^{-6}$. In the original target coordinates,
each member minimizes
\begin{equation}
 \mathcal{L}_{\mathrm{ADP}}=
 \left\langle
 \frac{(\widehat y-y)^2}{\sigma_y^2}
 +\frac{(\widehat g-g)^2}{\sigma_g^2}
 \right\rangle_{\mathrm{demo}},
 \label{eq:adp_loss}
\end{equation}
where $\sigma_y^2$ and $\sigma_g^2$ are the training variances computed
with equal weight per demonstration. The brackets average over
contexts within each demonstration and then over demonstrations.
We optimize with AdamW using a learning rate and weight decay of
$10^{-3}$, a nominal batch size of $256$, and up to $150$ epochs with
validation patience $20$. For each member, we keep the
checkpoint with the lowest weighted joint validation loss. For
calibration and evaluation, we undo arm-target standardization and
average the members' predictions.

\subsection{Demonstration splits}

Within each LIBERO suite, we allocate approximately $80\%/10\%/10\%$
of the demonstrations to training, validation, and testing. We keep
each demonstration intact and assign duplicates to the same partition.
Table~\ref{tab:supp_adp_training} lists the resulting splits. We
freeze the ensemble and its calibration before evaluating the
held-out test demonstrations.

\begin{table}[!htbp]
\centering
\caption{ADP training, validation, and test splits. Each cell gives the numbers of demonstrations and contexts.}
\label{tab:supp_adp_training}
\small
\setlength{\tabcolsep}{4pt}
\begin{tabular}{@{}lrrr@{}}
\toprule
Suite & Training & Validation & Test \\
\midrule
Spatial & 346 / 42,645 & 43 / 5,208 & 43 / 5,117 \\
Object  & 368 / 54,341 & 43 / 6,350 & 43 / 6,293 \\
Goal    & 340 / 41,105 & 44 / 5,469 & 44 / 5,468 \\
Long    & 303 / 81,171 & 38 / 10,125 & 38 / 10,173 \\
\bottomrule
\end{tabular}
\end{table}
\section{HRP Architecture and Training}
\label{sec:training_hrp}

\subsection{Observation and action tokens}

The History-conditioned Reference Predictor (HRP) builds observation
tokens from features computed by the frozen vision-language backbone
at prefill. We average-pool the $16\times16$ spatial grid of each camera
view (main and wrist) to $4\times4$ and average the language features
over valid tokens. This yields $33$ vectors of width $2{,}048$. We
apply a shared projection to map each vector to width $64$,
concatenate the results, and project them to width $256$. We add the
embedding of the normalized $32$-dimensional robot state to obtain an
observation token.

To encode a past action chunk, we apply the frozen VLA input
projection to each padded $32$-dimensional normalized action. We
reduce the resulting $1{,}024$-dimensional embeddings to width $32$,
concatenate them across $P$ positions, and project the result to
one action token. A parallel projection maps the $P$ RMS-scaled
six-axis action differences to a $256$-dimensional vector, which we
add to that token. We apply layer normalization to visual and action
embeddings before their per-position projections and use GELU before
packing. We interleave observation and action tokens in the
Transformer input sequence
\begin{equation}
 [\, O_0, U_0, O_1, U_1,\ldots,O_{t-1},U_{t-1},O_t\,],
 \label{eq:supp_hrp_tokens}
\end{equation}
where $O_t$ encodes context $c_t$ and $U_t$ encodes the chunk executed
after observing $c_t$. We add learned observation or action type
embeddings and sinusoidal encodings of absolute sequence positions.
The causal Transformer has two layers, width $256$, four heads,
feed-forward width $1{,}024$, and dropout $0.1$. At $O_t$, the causal mask limits attention
to observations through $t$ and action chunks through $t-1$. Two
linear heads at $O_t$ predict the $P\times6$ normalized arm action
components and $P$ gripper logits of the reference chunk. We map
nonnegative gripper logits to physical command $+1$ and negative
logits to $-1$, then normalize the resulting commands.

\subsection{Training objectives}
\label{sec:supp_hrp_objective}

We train on consecutive $P$-action chunks from demonstrations. A key
padding mask excludes padded observation and action tokens within
each batch. A validity mask restricts the loss to observed action
positions, including those in incomplete terminal chunks. Let
$a_{t,i}$ and $\widehat a_{t,i}$ denote the demonstrated and predicted
normalized arm actions. Let $u_{t,i}$ indicate a nonnegative physical
gripper command and $\widehat\ell_{t,i}$ denote the predicted gripper
logit. We supervise the arm actions, gripper commands, and action
differences with the losses
\begin{align*}
 \mathcal L_{\mathrm{arm}} & =
 \left\langle\tfrac{1}{6}\|\widehat a_{t,i}-a_{t,i}\|_2^2\right\rangle_{\mathrm{valid}},\\
 \mathcal L_{\mathrm{grip}} & =
 \left\langle \operatorname{BCEWithLogits}(\widehat\ell_{t,i},u_{t,i})\right\rangle_{\mathrm{valid}},\\
 \mathcal L_{\Delta} & =
 \left\langle\tfrac{1}{6}\|\widehat\delta_{t,i}-\delta_{t,i}\|_2^2\right\rangle_{\mathrm{valid}}.
\end{align*}
The reduction $\langle\cdot\rangle_{\mathrm{valid}}$ first averages
valid positions within each demonstration and then averages across
demonstrations. We define the normalized difference target as
$\delta_{t,i}=(a_{t,i}-a_{t,i-1})\oslash s_\Delta$, where $s_\Delta$
is the channel-wise training RMS in normalized action coordinates and
$\oslash$ denotes element-wise division. We compute
$\widehat\delta_{t,i}$ from the predicted actions. At the first
position of each chunk, both differences use the preceding
demonstrated action as their anchor. At the start of a demonstration,
the anchor corresponds to zero physical arm control. We give each
term unit weight.
\begin{equation}
 \mathcal{L}_{\mathrm{HRP}}=\mathcal L_{\mathrm{arm}}
 +\mathcal L_{\mathrm{grip}}+\mathcal L_\Delta.
 \label{eq:hrp_loss}
\end{equation}
We estimate the difference scale on $1{,}357$ training demonstrations
across all four suites, weighting each demonstration equally. We
floor the physical RMS at $10^{-6}$ before mapping the scales to
normalized action coordinates and reuse the resulting scales during
suite-specific adaptation.

\subsection{Optimization and suite adaptation}
\label{sec:supp_hrp_optimization}

We initialize the joint model from a full-history next-chunk predictor
with separate arm and gripper heads, and set the output of the added
difference branch to zero at initialization. We then adapt the joint
checkpoint on each suite's training partition. All five runs use
AdamW with weight decay $10^{-4}$, gradient-norm clipping at $1$,
and batches of $16$ demonstrations. We use a
learning rate of $10^{-4}$ for joint training and $3\times10^{-5}$
for adaptation, with up to $100$ epochs and patience $12$. We select
the checkpoint that minimizes the sum of validation arm MSE and
gripper binary cross-entropy.

\section{Gate Calibration and Runtime Implementation}
\label{sec:training_calibration}
\label{sec:gate_calibration}

\subsection{Weighted Empirical Calibration}
We calibrate ADP separately for each LIBERO suite. Let $\widehat y_{ni}$
denote the ensemble's predicted log arm dispersion for context $i$ in
training demonstration $n$. We assign each context weight $w_{ni}=1/T_n$,
where $T_n$ is the number of contexts in demonstration $n$, and pool the
predictions across tasks to construct the weighted empirical CDF
\begin{equation}
 C(y)=\frac{\sum_{n,i}w_{ni}\mathbb{I}[\widehat y_{ni}\le y]}
 {\sum_{n,i}w_{ni}}.
 \label{eq:gate_cdf}
\end{equation}
This weighting gives each demonstration equal total mass. To evaluate
$C(y)$, we read the cumulative mass at the largest stored prediction at
or below $y$. The score is zero below the smallest stored prediction.
We then map the training predictions through $C$ and set $\eta_k$ to the
weighted $(1-\beta)$ quantile of the scores for task $k$. We use the
smallest score at which the cumulative weight reaches $1-\beta$ of the
task's total weight. We hold the suite CDF and task thresholds fixed
during evaluation.

At an eligible replan $t$, we map the current prediction $\widehat y_t$
to the score $s_t$ and compare it with the threshold for the current
task $k(t)$
\begin{equation}
 s_t=C(\widehat y_t),\qquad
 b_t=\mathbb{I}[s_t>\eta_{k(t)}].
 \label{eq:supp_adp_trigger}
\end{equation}
Here $\mathbb{I}$ denotes the indicator function. The gate opens only
when the score strictly exceeds the threshold.

We set $\beta=0.10$ to define the upper tail of the weighted training
scores. Table~\ref{tab:supp_gate_cal} gives the calibration set sizes
and threshold ranges. During execution, trigger frequency depends on
the contexts visited by the policy, and each triggered window can guide
multiple action chunks.

\begin{table}[!htbp]
\centering\small
\caption{Gate calibration populations and ranges of the ten task thresholds per LIBERO suite.}
\label{tab:supp_gate_cal}
\setlength{\tabcolsep}{3pt}
\begin{tabular*}{\columnwidth}{@{\extracolsep{\fill}}lrrc@{}}
\toprule
Suite & Demos & Contexts & Range of $\eta_k$\\
\midrule
Spatial & 346 & 42,645 & $[0.7265,\,0.9649]$\\
Object  & 368 & 54,341 & $[0.8465,\,0.9311]$\\
Goal    & 340 & 41,105 & $[0.6493,\,0.9582]$\\
Long    & 303 & 81,171 & $[0.7429,\,0.9775]$\\
\bottomrule
\end{tabular*}
\end{table}

\subsection{Candidate Generation and Selection}
At each guided replan, we rank $K=10$ candidate action chunks. Candidate
zero is the ordinary prediction after all $F=10$ flow evaluations.
When we check the gate, the ordinary prediction resumes from the
intermediate state used to extract the gate features. We draw nine
additional Gaussian initializations independently and run the same
ten flow evaluations as one batch. The candidates share the current
context and its prefill.

HRP produces a reference action chunk $\widehat A_t$. We express each
candidate $\bar A_t^{(j)}$ in the same normalized action coordinates
as the reference. The projection $\Pi_{\mathrm{arm}}$ selects the
$d_{\mathrm{arm}}=6$ arm channels. We compute the mean squared distance
over all $P=10$ positions in double precision and select the candidate
with the smallest distance
\begin{equation}
 \begin{aligned}
 d_t^{(j)} &= \frac{1}{P d_{\mathrm{arm}}}
 \left\|\Pi_{\mathrm{arm}}
 \left(\bar A_t^{(j)}-\widehat A_t\right)\right\|_F^2,\\
 j^\star &= \arg\min_{0\leq j<K} d_t^{(j)}.
 \end{aligned}
 \label{eq:supp_candidate_selection}
\end{equation}
Here $\|\cdot\|_F$ denotes the Frobenius norm. We break ties by choosing
the smallest candidate index and map its arm and gripper commands back
to the environment action space. The default LIBERO setting is $E=P=10$.

\section{Additional Experimental Details}
\label{sec:experimental_setup}

\subsection{LIBERO Tasks and Evaluation Protocol}
\label{sec:supp_libero_protocol}
We use a common protocol for the full method, the fixed full-horizon
baseline, and the ablations that apply guidance at every replan after
warm-up, sample candidates uniformly, or rank candidates against the
previously executed chunk. We follow the default task order in
LIBERO-Spatial, Object, Goal, and Long (\texttt{libero\_10}). For each task,
we run 50 trials from the benchmark's stored initial states 0--49,
pairing the state indices across these methods. After 10 settling
steps, we allow up to 210, 270, 290, and 510 policy actions in Spatial,
Object, Goal, and Long, respectively. A trial ends on task success,
environment termination or truncation, or exhaustion of the action
budget. We count success using the benchmark predicate, compute each
suite's success rate (SR) across all 500 trials, and average the four
suite rates to obtain Avg.\ SR.

\subsection{Baseline Implementation Details}
\label{sec:supp_baselines}
All LIBERO methods use the same frozen $\pi_{0.5}$ checkpoint.
Table~\ref{tab:supp_baselines} summarizes the baseline configurations.
At each replan, the
fixed-horizon baselines obtain a new prediction and execute either the
full chunk or its first half.

\begin{table}[!htbp]
  \centering
  \caption{LIBERO baseline settings. $P$ counts predicted steps per action chunk,
  $E$ counts executed steps before replanning, and $F$ counts action-expert
  forward passes per candidate chunk.}
  \label{tab:supp_baselines}
  \small
  \begin{tabular}{@{}lp{0.65\columnwidth}@{}}
    \toprule
    Method & Runtime configuration \\
    \midrule
    Fixed ($E=P$) & $P=E=F=10$, one ordinary sample per replan. \\
    Fixed ($E=P/2$) & Execute the first half of each predicted chunk. \\
    AAC & Official $\pi_{0.5}$ LIBERO code configuration. \\
    AutoHorizon & Official configuration with 50 trials per task
    (originally 25). $P=F=10$, one sample per replan, and bidirectional
    soft-pointer selection of $E\in\{1,\ldots,10\}$. \\
    RTC & $P=F=10$, $E=5$, synchronous with zero simulated delay. \\
    VeriVLA & Two-axis trigger with latent world-model verification.
    Ranks candidates by predicted task progress gain. \\
    RoboMonkey & VLM-based candidate scoring and ranking, following the
    RoboMonkey baseline in the same LIBERO comparison. \\
    \bottomrule
  \end{tabular}
\end{table}

We follow the configurations in the official
\href{https://github.com/Adaptive-Action-Chunking/libero/tree/main/pi05_benchmark}{AAC}
and \href{https://github.com/hatchetProject/AutoHorizon}{AutoHorizon}
evaluation code. For AutoHorizon, we increase the number of trials
per task from 25 to 50. Its native client assigns action budgets of 220, 280, 300,
and 520 to Spatial,
Object, Goal, and Long, respectively, with 10 additional settling steps.

RTC generates its first chunk with ordinary inference. At subsequent
replans, the five unexecuted actions from the preceding prediction
serve as a soft prefix constraint. Each prediction requires one
prefill and ten action-expert evaluations. From the second chunk
onward, each flow step also computes one vector--Jacobian product
for guidance.

For VeriVLA and RoboMonkey, we follow the $\pi_{0.5}$ evaluation protocol
of \href{https://arxiv.org/html/2610.21985v1}{Sun et al. (2026, Sec.~4.2, Table~3)}
on LIBERO, with 50 trials per task. VeriVLA uses a two-axis trigger based
on temporal variation within action chunks and variance across sampled
chunks. When triggered, it draws additional candidates and uses a latent
world model to estimate the task progress gained by executing each chunk.
It then selects the chunk with the largest predicted gain. For RoboMonkey,
we score and rank candidate chunks using the vision-language model
verifier adopted in the same LIBERO comparison.

\subsection{Real-World Training and Evaluation Protocol}
\label{sec:supp_real_world}
\paragraph{Setup.}
We evaluate on a Galaxea R1 Lite using RGB images from the main and wrist
cameras at a native resolution of $640\times480$. Each action specifies
six absolute joint targets for the right arm and an open or close
command for the two-finger gripper. The real-world protocol uses 100 demonstrations
per task, collected by leader--follower teleoperation, to fine-tune $\pi_{0.5}$
with LoRA. We evaluate each task over 50 trials with varied initial
object placements.

\paragraph{ADP training and calibration.}
We share one ADP ensemble across tasks and follow
Sec.~\ref{sec:training_adp} for its MLPs, attention features, and
AdamW settings. We append a two-dimensional one-hot task indicator
and the frame index divided by $1{,}056$ to the attention features.
At each observation, we sample 20 action chunks independently to
compute the six-joint log-dispersion target (Eq.~\eqref{eq:supp_dispersion}).
For the auxiliary gripper disagreement target, we assign commands of
at least 50 on the robot's 0--100 scale to one gripper state. We use
the trajectory-weighted loss in Eq.~\eqref{eq:adp_loss}.
With a 150-epoch cap and early-stopping patience of 20 epochs, we
select epochs 16, 22, and 15 by the lowest joint validation loss
for each ensemble member.

We average the arm predictions in log space and calibrate each task's
threshold at the trajectory-weighted 90th percentile of its training
scores. Guidance triggers when the arm score strictly exceeds this
threshold. On the held-out split, the frozen ensemble achieves a pooled
Spearman correlation of $0.9017$ at the $E=10$ replanning queries.

\paragraph{HRP training.}
We train one HRP for both tasks using the full-history causal
Transformer in Sec.~\ref{sec:training_hrp}. Its history includes all
seven action channels, and it predicts normalized targets for the six
arm joints and one gripper logit at each of the ten future steps. We use
the training objective in Sec.~\ref{sec:supp_hrp_objective}. For gripper
supervision, we label demonstrated SDK commands of at least 50 on the
0--100 scale as open and lower commands as closed. We estimate each
joint's RMS on the training split and normalize the physical zero
command for the first-chunk anchor using the action quantiles of the
real-robot $\pi_{0.5}$ policy. We train from scratch with AdamW at a
constant learning rate of $3\times10^{-5}$ and follow
Sec.~\ref{sec:supp_hrp_optimization} for the remaining optimizer settings
and checkpoint selection.

We score success after the gripper releases the object. In
Cube-in-Basket, the Rubik's cube must remain inside the basket. In
Block Stacking, the orange block must remain supported by the cube.
Our method succeeds in 40 of 50 Cube-in-Basket trials and 38 of 50 Block
Stacking trials. The $\pi_{0.5}$ baseline succeeds in 32 and 28 trials,
respectively.

\section{Additional Analysis and Results}
\label{sec:supp_additional_analysis}

\subsection{Attention at Low- and High-Dispersion Contexts}
\label{sec:supp_attention_examples}

\begin{figure}[!htbp]
    \centering
    \includegraphics[width=.96\textwidth]{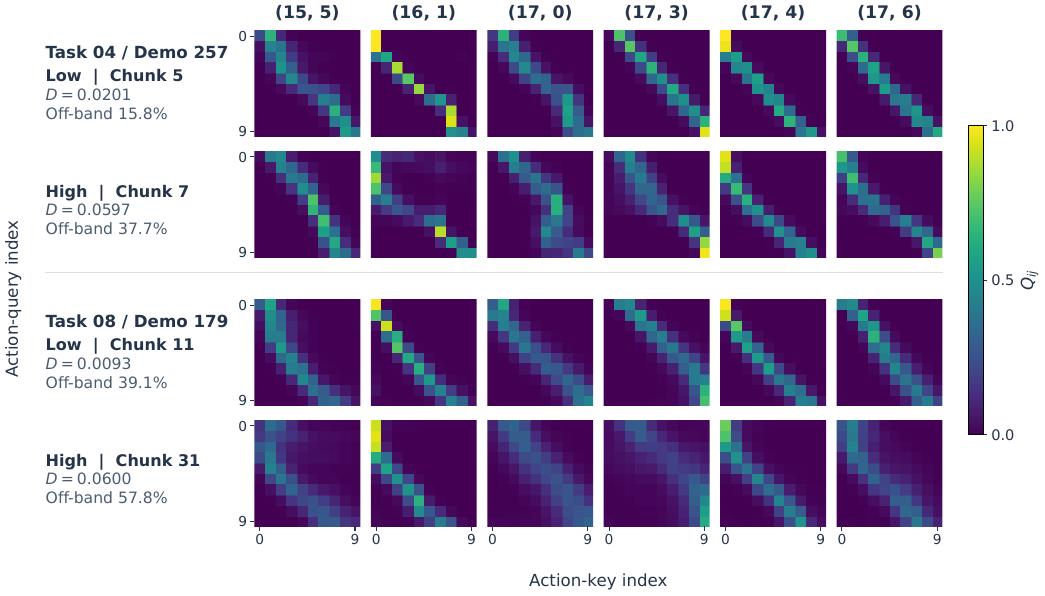}
    \caption{Attention maps at lower and higher arm-action dispersion.
    Each pair shows two observations from the same LIBERO-Long
    training demonstration. $D$ denotes the sampled arm-action
    dispersion defined in Eq.~\eqref{eq:supp_dispersion}.
    Off-band is the percentage of attention weight more than one cell
    from the main diagonal ($|i-j|>1$), averaged over queries and
    heads after row normalization. Rows and columns index action
    queries and keys, respectively. Column titles give the layer
    and head indices. All indices are zero-based. The maps use
    flow index 2 and a common color scale.}
    \label{fig:supp_attention_examples}
\end{figure}

Figure~\ref{fig:supp_attention_examples} illustrates how attention
varies with sampled arm-action dispersion $D$ in two LIBERO-Long
expert demonstrations. At lower $D$, attention is concentrated near
the main diagonal, with action queries attending primarily to nearby
action positions. At higher $D$, all six heads assign more weight
to positions farther from the diagonal. This correspondence motivates
ADP, which predicts conditional arm-action dispersion from the
attention recorded in a single standard policy inference.

\subsection{Held-out ADP Predictions}
\label{sec:supp_adp_analysis}

\begin{figure}[!htbp]
    \centering
    \includegraphics[width=.96\textwidth]{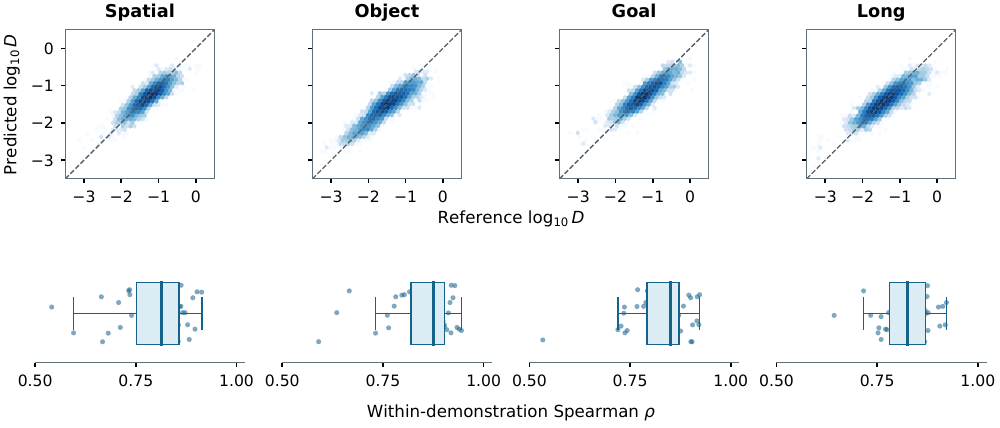}
    \caption{Full ADP on held-out demonstrations. The top row shows
    reference and predicted log dispersion for each test context.
    Cell intensity encodes the context count on a logarithmic scale
    within each suite. The dashed line marks equality. In the bottom
    row, dots represent individual demonstration correlations, and
    boxes show the median and interquartile range.}
    \label{fig:supp_adp_held_out}
\end{figure}

We evaluate ADP on 43, 43, 44, and 38 held-out demonstrations from
Spatial, Object, Goal, and Long, respectively, covering 5,117, 6,293,
5,468, and 10,173 contexts. Figure~\ref{fig:supp_adp_held_out} shows the
predictions on the original log-dispersion scale and the distribution
of Spearman correlations computed within demonstrations. We average one
rank correlation per demonstration to obtain the suite mean. For RMSE,
we average squared log-dispersion errors within each demonstration,
then average across demonstrations and take the square root.

We estimate two-sided $95\%$ confidence intervals for the suite mean
Spearman correlation using $100{,}000$ bootstrap draws. Within each task, we resample whole demonstrations with
replacement and preserve the original sample size. Let $n_k$ be the
number of demonstrations in task $k$ and $s_k^2$ the sample variance of
their correlations. For $N=\sum_k n_k$, the squared standard error is
$\widehat{\mathrm{SE}}^2=\sum_k(n_k/N)^2s_k^2/n_k$. We recompute the
suite mean and its standard error in each draw, then invert the
$2.5$th and $97.5$th percentiles of
$(\hat\rho^*-\hat\rho)/\widehat{\mathrm{SE}}^*$ using the original
standard error.

For the attention ablation, we use the frozen \textit{Full}
predictions and train both masked variants from scratch for each of
the four LIBERO suites. \textit{No Attention} retains the 10-dimensional
task one-hot vector and the executed-action count divided by 510, for 11
active inputs. \textit{D2-only} adds the $D^2$ statistic from each of the
six attention heads (Table~\ref{tab:supp_adp_features}), for 17 active
inputs. We mask all other standardized inputs during training and
inference. In the first layer, omitting their contributions is
equivalent to zeroing those inputs in the full $1{,}457\to128\to64$
two-output MLP.

Both variants use the same demonstration splits
(Table~\ref{tab:supp_adp_training}), training-set normalization, and
arm-dispersion and gripper-disagreement targets as \textit{Full}.
For each variant and suite, we train three independently initialized
members on CPU with the demonstration-weighted joint loss in
Eq.~\eqref{eq:adp_loss}. We use AdamW with a learning rate and weight
decay of $10^{-3}$ and a nominal batch size of 256 contexts. Training
runs for up to 150 epochs and stops after 20 epochs without
improvement in the weighted joint validation loss. We retain each
member's checkpoint at its minimum validation loss and freeze the
ensemble before testing. We undo arm-target standardization before
averaging the three predictions.

To compare variants, we pair within-demonstration Spearman
correlations before resampling. We estimate $95\%$ percentile
confidence intervals for the paired differences using $2{,}000$
resamples of whole demonstrations within each task.

\subsection{Boundary Jerk at Complete Guidance Windows}
\label{sec:supp_boundary_jerk}

For the boundary jerk analysis, we select 25 LIBERO-Long initial states
on which the guided rollout succeeds and its paired native rollout fails. These guided rollouts contain
44 triggers, including nine shortened windows. Three trajectories
never trigger and one has only a shortened window. We analyze the 35
complete windows from the remaining 21 trajectories.

At each trigger, we compare guided and unguided continuations from the
same executed prefix, simulator state, and random-number state. Each
branch then follows its own inference and execution procedure. A
complete window spans one pre-trigger chunk and three subsequent
chunks. We record 41 Cartesian end-effector positions along the executed
trajectory, $\mathbf{p}_0,\ldots,\mathbf{p}_{40}$, at
$\Delta t=0.05$\,s. We compute the translational jerk magnitude directly
from these positions without smoothing,
\begin{equation}
  j_i=\frac{\lVert
     \mathbf{p}_{i+3}-3\mathbf{p}_{i+2}
     +3\mathbf{p}_{i+1}-\mathbf{p}_{i}
     \rVert_2}{(\Delta t)^3},
  \quad i=0,\ldots,37 .
  \label{eq:supp_boundary_jerk}
\end{equation}
At join $k$, located at $b_k=10k$ for $k\in\{1,2,3\}$, we average
the two finite differences that span the join to obtain
$J_{B_k}=(j_{b_k-2}+j_{b_k-1})/2$. We average the three join values
within each window, then average windows within each trajectory. The
relative reduction is $100(1-\mu_{\mathrm{on}}/\mu_{\mathrm{off}})$,
where each $\mu$ is the mean over the 21 trajectories. We compute
marginal $95\%$ percentile intervals using $20{,}000$ paired bootstrap
draws of whole trajectories. Each draw retains
all complete windows and both branches of each sampled trajectory.

Across these trajectories, guidance lowers the trajectory-weighted
mean boundary jerk by $21.1\%$ (Table~\ref{tab:supp_jerk_joins}). The
median reduction across windows is $16.7\%$, and jerk decreases at
all three joins in 10 of the 35 windows.

\begin{table}[!htbp]
    \centering
    \caption{Trajectory-weighted boundary jerk in m/s$^3$.
    The $95\%$ confidence interval (CI) is for the relative reduction.}
    \label{tab:supp_jerk_joins}
    \small
    \setlength{\tabcolsep}{3.5pt}
    \begin{tabular*}{\columnwidth}{@{\extracolsep{\fill}}lrrrr@{}}
        \toprule
        Join & Off & On & Reduction (\%) & CI (\%) \\
        \midrule
        Overall & 5.395 & 4.259 & 21.1 & [10.3, 30.7] \\
        $B_1$ & 6.600 & 5.826 & 11.7 & [3.5, 22.6] \\
        $B_2$ & 5.704 & 4.035 & 29.3 & [13.9, 38.6] \\
        $B_3$ & 3.882 & 2.915 & 24.9 & [3.6, 40.9] \\
        \bottomrule
    \end{tabular*}
\end{table}

\section{Computational Efficiency}
\label{sec:supp_efficiency}

\subsection{Shared Prefill and Parallel Candidate Generation}
At each replan, we encode the multimodal context once with the frozen
VLA backbone. Prefill produces the prefix key--value cache and hidden
features from the observation and instruction. The action expert then
performs flow-based denoising on candidate-specific action tokens.
Different initial noise samples change the action suffix while the
context prefix is shared. We use the same cached keys and values at
each flow step and reuse the prefix features for HRP.

We start the ordinary candidate in a batch of one. When we check the
gate, ADP reads its attention at the third flow evaluation. If guidance
is active, we broadcast the same prefix cache to a single batch of nine
additional noise samples. Each of the ten flow calls processes the
nine suffixes together, amortizing kernel launches across the batch.
All ten candidates reuse the same prefix computation.
The ordinary candidate completes its own remaining flow steps. We then
rank all ten against the history-conditioned HRP reference using
Eq.~\eqref{eq:supp_candidate_selection}. An unguided replan executes the
ordinary candidate.

\Needspace{.55\textheight}
\subsection{Inference Latency Analysis}
Table~\ref{tab:supp_latency} reports the mean latency of each inference stage in the real-robot experiments.

\begin{table}[!htbp]
\centering\small
\caption{Measured real-robot path timings (top) and mean model-core latency under three-replan guidance (bottom), in milliseconds. The lower panel uses the measured path latencies and Eq.~\eqref{eq:supp_latency}, where $p$ is the trigger rate among eligible replans. Overhead is relative to the native model latency.}
\label{tab:supp_latency}
\renewcommand{\arraystretch}{.93}
\begin{tabular*}{\linewidth}{@{\extracolsep{\fill}}lr@{}}
        \toprule
        Measured path or component & Mean (ms) \\
        \midrule
        Shared VLA prefill & 40.16 \\
        ADP evaluation & 0.93 \\
        HRP reference (guided path) & 2.16 \\
        Nine additional candidates (one batch) & 46.09 \\
        Candidate ranking & Path-level timing \\
        Native $\pi_{0.5}$ (model) & 84.14 \\
        Untriggered (model core, one candidate) & 88.14 \\
        Guided (model core, ten candidates) & 131.74 \\
        Guided (server inference) & 140.87 \\
        \bottomrule
    \end{tabular*}
\par\smallskip
\setlength{\tabcolsep}{2pt}
\begin{tabular*}{\linewidth}{@{\extracolsep{\fill}}lrrrrr@{}}
\toprule
Trigger $p$ & $0\%$ & $5\%$ & $\mathbf{10\%}$ & $20\%$ & $100\%$ \\
\midrule
Mean (ms) & 88.14 & 94.09 & \textbf{99.04} & 106.83 & 131.74 \\
Overhead & $+4.76\%$ & $+11.83\%$ & $\mathbf{+17.72\%}$ & $+26.97\%$ & $+56.58\%$ \\
\bottomrule
\end{tabular*}
\end{table}

The model-core timer includes prefill, ADP, HRP, denoising, and the Arm6
distance computation. The server timer also covers final selection and
action postprocessing. We report candidate ranking at the path level.
The nine-candidate measurement covers the batched action-expert calls
and cache broadcast. The component timings are already accounted for
within their respective path totals.

Each trigger guides the current replan and the next two. Let $N$ be
the number of replans at which ADP checks the gate and $m$ the number
of triggers. The trigger rate is $p=m/N$. ADP skips the gate on the two
continuation replans. After warm-up and ignoring truncated windows,
$m$ triggers yield $3m$ guided replans out of $N+2m$ total, giving a
guided fraction of $3m/(N+2m)=3p/(1+2p)$. Using the measured model-core
means $T_{\mathrm{ordinary}}=88.14$\,ms for one candidate and
$T_{\mathrm{guided}}=131.74$\,ms for ten candidates, we obtain
\begin{equation}
 T_{\mathrm{avg}}(p) =
 \frac{(1-p)T_{\mathrm{ordinary}} + 3pT_{\mathrm{guided}}}{1+2p} .
 \label{eq:supp_latency}
\end{equation}

At an eligible trigger rate of $10\%$, $25\%$ of replans are guided.
The mean model-core latency is $99.04$\,ms per replan, $17.72\%$ above
native $\pi_{0.5}$ ($84.14$\,ms).

\end{document}